\documentclass[10pt,twocolumn,letterpaper]{article}

\usepackage[pagenumbers]{cvpr}

\renewcommand{\paragraph}[1]{\vspace{.5em}\noindent\textbf{#1.}}

\usepackage{amsthm}
\newtheorem{lemma}{Lemma}
\newtheorem{theorem}{Theorem}

\usepackage{multirow}
\usepackage{colortbl}
\usepackage{adjustbox}
\usepackage{array}
\usepackage{pifont}
\newcommand{\cmark}{\ding{51}}
\newcommand{\xmark}{\ding{55}}

\usepackage[table]{xcolor}
\definecolor{navyblue}{HTML}{0071BC}

\usepackage{algorithm}
\usepackage{algpseudocode}

\usepackage[misc]{ifsym}

\definecolor{cvprblue}{rgb}{0.21,0.49,0.74}
\usepackage[pagebackref,breaklinks,colorlinks,allcolors=cvprblue]{hyperref}

\title{Think Like Doctor Strange: Marginalizing over Imagined Futures in Latent World-Action Models}

\makeatletter
\def\thanks#1{%
  \protected@xdef\@thanks{\@thanks \protect\footnotetext[0]{#1}}%
}
\makeatother

\author{%
Jiayi Zhou$^{1}$\quad Zuntao Liu$^{1}$\quad Xiuying Wang$^{2}$\quad Sifeng Shang$^{1}$\quad Chenyu Lin$^{1}$\quad Kaiyang Zhou$^{1, \textrm{\Letter}}$\thanks{$^{\textrm{\Letter}}~$Corresponding author}\\[4pt]
$^{1}$Hong Kong Baptist University\\
$^{2}$Beijing University of Posts and Telecommunications\\[4pt]
Project Page: \url{https://hkburobot.github.io/MIRAI-page/}
}

\makeatletter
\g@addto@macro\@maketitle{%
    \par\noindent
    \begin{minipage}{\textwidth}
    \centering
    \includegraphics[width=0.95\linewidth]{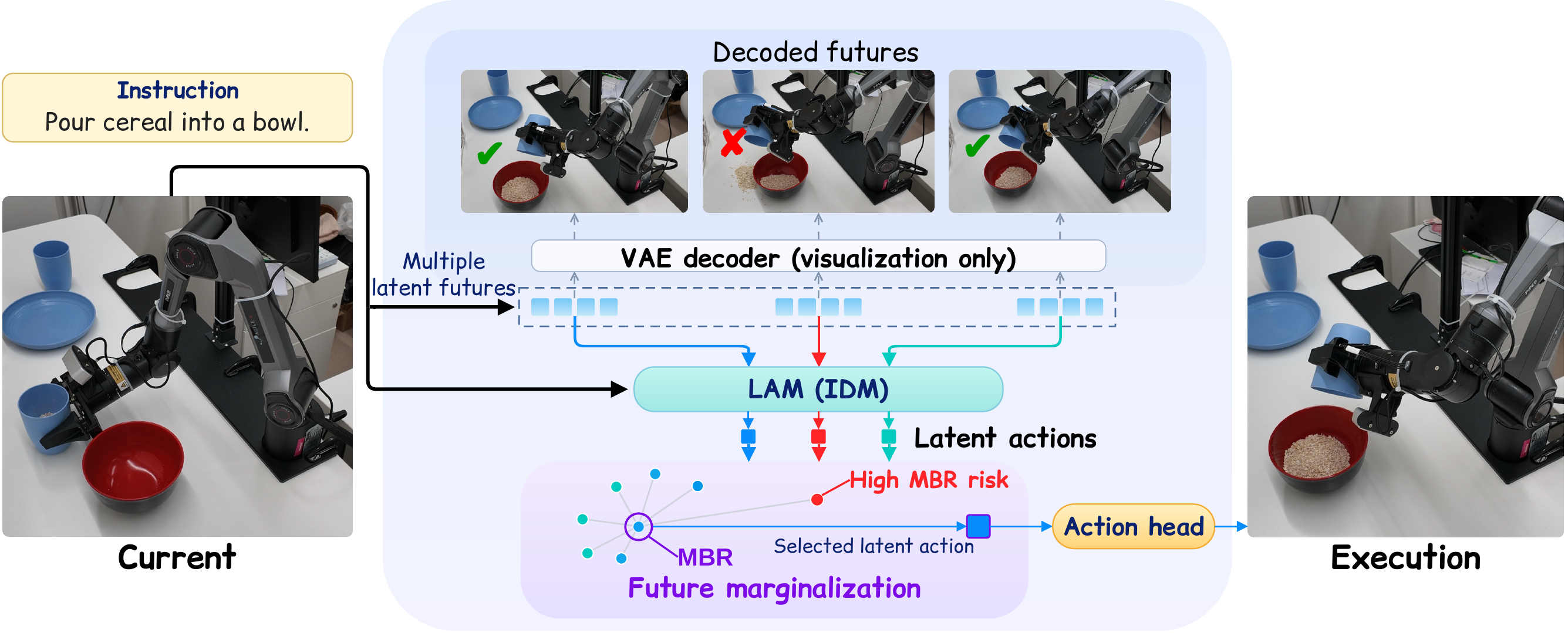}
    \captionsetup{hypcap=false}
    \captionof{figure}{\textbf{Concept of test-time future marginalization in MIRAI.} A latent action model (LAM), treated as an inverse dynamics model (IDM), maps multiple predicted futures to latent actions. Minimum Bayes Risk (MBR) decoding then selects the medoid for action chunk generation.}
    \label{fig:teaser}
    \end{minipage}
    \par
}
\makeatother

\begin{document}

\maketitle
\begin{abstract}
World-action models (WAMs), which predict futures to guide robot control, mostly rely on extensive action supervision and condition action prediction on a single sampled future that is vulnerable to errors.
We introduce MIRAI, a latent WAM that marginalizes over multiple latent futures for action prediction and is pretrained in a self-supervised way on about 1,400 hours of video without using action labels. Specifically, MIRAI consists of a latent action model and a video world model, which are jointly trained for future reconstruction in the latent VAE space. Moreover, we propose a test-time future marginalization scheme based on the Minimum Bayes Risk decoding for estimating the marginal latent action distribution.
MIRAI achieves an average success rate of 98.8\% on LIBERO, outperforming leading baselines such as $\pi_{0.5}$ and LingBot-VA, and attains success rates of 79.3\% on LIBERO-Plus and 85.0\% in real-world manipulation. On CALVIN ABC-D, future marginalization increases the average number of completed consecutive tasks from 3.73 to 4.34.
\end{abstract}

\section{Introduction}
\label{sec:intro}

Recent progress in robotic manipulation has been driven by two prominent paradigms: vision-language-action models (VLAs) and world-action models (WAMs). VLAs are built on top of vision-language models, which encapsulate rich semantic knowledge and possess powerful reasoning capabilities~\cite{black2024pi_0,intelligence2025pi_,kim2024openvla,kim2025fine,brohan2023rt}. WAMs~\cite{yuan2026fast,li2026causal, bi2026motus, wu2024unleashing,pmlr-v267-hu25g}, on the other hand, are based on video world models~\cite{wan2025wan,blattmann2023stable}, which aim to jointly predict actions and future observations with the hope that the latter can improve the former. Compared with VLAs, WAMs contain spatiotemporal priors and knowledge of environmental dynamics learned in video generative modeling and have recently been proven more effective in controlling robots~\cite{dyna2026dyna2}. However, most existing paradigms rely on extensive action-labeled demonstrations for pretraining, which is difficult to scale up due to the cost of data collection~\cite{vuong2023open}.

A common way to ease the data bottleneck is to learn discrete pseudo-actions from unlabeled videos via a so-called latent action model~\cite{schmidt2024learning,ye2025latent}, which chains an inverse dynamics model (IDM) and a forward dynamics model (FDM) and can be trained in a self-supervised way: the IDM predicts the action between current and future frames, while the FDM reconstructs future frames based on current frames and the action.

Two challenges remain in existing paradigms. First, incorporating latent actions into policy learning often involves multiple training and alignment stages, e.g., first pretraining a latent action model for pseudo-label generation, then pretraining a VLA/WAM using the generated pseudo-labels, and finally finetuning the model on downstream tasks~\cite{BuQ-RSS-25,schmidt2024learning,ye2025latent,li2026latent,li2026causal}. In this pipeline, the latent action model and the downstream action prediction model often operate in different latent spaces, which capture the same physical transitions but with different geometries. Such a mismatch can make it challenging to align the latent action model with the action model. Second, existing WAMs mostly rely on a single sampled future for action generation. This overlooks the diversity of possible future outcomes. Once the predicted future is inaccurate, the error will be propagated to subsequent action chunk prediction~\cite{li2026causal,pmlr-v267-hu25g,wu2024unleashing}.

In this work, we propose \textbf{MIRAI} (\textbf{M}arginalizing over \textbf{I}magined Futu\textbf{r}es with Latent \textbf{A}ct\textbf{i}ons), a latent WAM that marginalizes over multiple futures in the latent VAE space shared by a latent action model and a video world model. This shared space allows the model to infer latent actions using multiple futures and perform test-time marginalization in a seamless way. Training consists of two stages. First, the latent action model and the video world model are jointly trained using future video reconstruction on around 1,400 hours of unlabeled egocentric video data. Second, a new action prediction head is attached to the model and finetuned on downstream tasks using action-labeled data. Unlike previous methods, MIRAI does not require a separate pseudo-labeling step.

Instead of using a single predicted future, MIRAI ``imagines'' multiple possible futures in the latent space and marginalizes over them for more accurate action prediction (see Fig.~\ref{fig:teaser}). This idea, named \textit{test-time future marginalization}, is realized by a sample-based Minimum Bayes Risk (MBR) decoding strategy, which identifies the medoid latent action that best reflects agreement among predicted futures.

We evaluate MIRAI on three simulation benchmarks and six real-world manipulation tasks. On LIBERO, MIRAI achieves an average success rate of 98.8\% across all four suites, outperforming leading baselines such as $\pi_{0.5}$ and LingBot-VA. MIRAI also achieves strong performance under distribution shifts on LIBERO-Plus without further fine-tuning. On CALVIN ABC$\rightarrow$D, future marginalization increases the average number of completed consecutive tasks from 3.73 to 4.34. On a real robot arm, MIRAI achieves the highest average success rate among the baselines and demonstrates great potential in long-horizon tasks.

Our contributions are threefold: 1) We introduce MIRAI, a latent WAM that unifies latent action learning and future prediction in a video world model’s latent space. The architecture simplifies training and does not require additional alginment or pseudo-labeling. 2) We propose test-time future marginalization, a theoretically grounded approach that improves action generation by marginalizing over multiple latent futures. 3) Experiments on simulation benchmarks and real-world settings demonstrate MIRAI’s strong performance and data efficiency across diverse manipulation tasks, including challenging long-horizon scenarios.

\section{Related Work}
\label{related_work}

\paragraph{World-action models}
WAMs build robot policies on video world models with the key idea that future prediction can help improve action generation. Most methods, such as UniPi~\cite{du2023learning}, SuSIE~\cite{black2024zero}, and CLOVER~\cite{bu2024closed}, generate visual plans and predict actions through an IDM or a low-level policy. Other methods condition action prediction on predictive video features~\cite{pmlr-v267-hu25g,pai2025mimic} or jointly model actions and future observations~\cite{zhu2025unified,yuan2026fast,bi2026motus}. For methods that infer actions from imagined futures, relying on a single sample can make control sensitive to errors in future prediction. MIRAI instead compares imagined futures through latent actions inferred by a frozen IDM. It approximates the marginal latent-action distribution using multiple sampled futures. Action prediction therefore accounts for agreement across multiple plausible futures.

\paragraph{Latent action pretraining}
Latent action models learn discrete pseudo-actions from unlabeled videos using an IDM and an FDM~\cite{schmidt2024learning,ye2025latent}. Latent actions can condition world models~\cite{bruce2024genie,gao2025adaworld} or serve as prediction targets or pseudo-labels for VLA such as LAPA~\cite{ye2025latent}, UniVLA~\cite{BuQ-RSS-25}, and GR00T N1~\cite{bjorck2025gr00t}. As our concurrent work, LAWA~\cite{li2026latent} and LaWAM~\cite{chen2026lawam} also use latent actions as pseudo-labels to train WAMs. However, their IDMs operate on DINO features, limiting their direct reuse for inferring latent actions from VAE latents generated by a video world model. Although LingBot-VA-2.0~\cite{zhang2026native} uses a shared latent space, it requires a separately trained tokenizer, adding further training stages. MIRAI instead reuses a frozen IDM in the video world model’s latent space as part of the control policy. This retains pretrained dynamics knowledge within the policy without an intermediate pseudo-labeling stage.
\section{Method}

\begin{figure*}[t]
    \centering
    \includegraphics[width=0.98\textwidth]{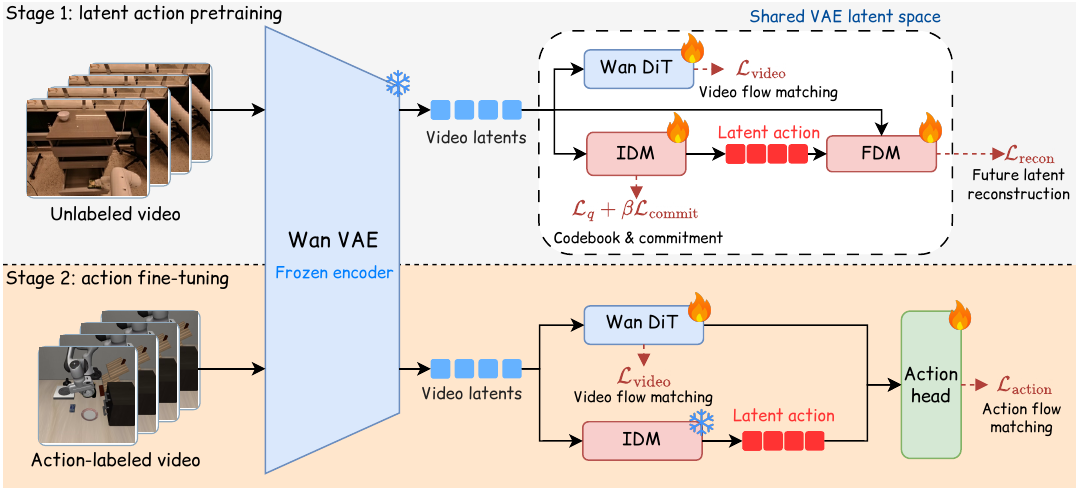}
    \caption{\textbf{Overview of MIRAI's two-stage training.} \textbf{Stage 1 (top)}: We jointly pretrain the video DiT and LAM on action-free videos in the latent space of a frozen VAE. The IDM infers latent actions, and the FDM reconstructs future latents. \textbf{Stage 2 (bottom)}: We fine-tune the video DiT and train an action head on action-labeled demonstrations. Language and proprioceptive conditioning are omitted for clarity.}
    \label{fig:method}
\end{figure*}

\subsection{Problem Formulation}
\label{sec:problem_formulation}

We consider robotic manipulation, where a policy predicts an action chunk $a=(a_t,\dots,a_{t+H-1})$ given the current observation $o_t$ and language instruction $l$. Let $h_t$ and $h^+$ denote the VAE representations of the current observation and the future video clip, respectively, and let $z$ denote a latent action describing the transition between them. We aim to model the latent-action policy $p(z\mid h_t,l)$ by marginalizing over possible future latents:
\begin{align}
p(z\mid h_t,l)
&=\int p(z,h^+\mid h_t,l)\,\mathrm{d}h^+
\label{eq:proof_marginalization}\\
&=\int p(z\mid h_t,h^+,l)\,p(h^+\mid h_t,l)\,\mathrm{d}h^+
\label{eq:proof_product_rule}\\
&=\int p_\phi(z\mid h_t,h^+,l)\,
             p_\theta(h^+\mid h_t,l)\,\mathrm{d}h^+.
\label{eq:proof_model_substitution}
\end{align}
This factorization motivates learning two components: a video world model $p_\theta(h^+\mid h_t,l)$ for future prediction and a latent IDM $p_\phi(z\mid h_t,h^+,l)$ for inferring latent actions from visual transitions. Here and throughout the following derivation, $p(z\mid h_t,l)$ denotes the latent-action policy induced by these two models.

As shown in Fig.~\ref{fig:method}, our core idea is to unify latent-action learning and world modeling in a shared latent space for marginalization over imagined futures.
We train MIRAI in two stages. Stage 1 pretrains the LAM and the video world model on large-scale videos without action supervision (Sec.~\ref{sec:stage1}). Stage 2 fine-tunes the video world model together with a new action head on action-labeled demonstrations (Sec.~\ref{sec:stage2}). At test time, we approximate marginalization over imagined futures with several future samples (Sec.~\ref{sec:marginalize}). We apply sample-based minimum Bayes risk (MBR) decoding to their latent actions.

\subsection{Stage 1: Latent Action Pretraining}
\label{sec:stage1}

The video world model is instantiated with Wan2.2-TI2V-5B~\cite{wan2025wan}. As shown in Fig.~\ref{fig:method} (top), the frozen Wan VAE compresses each clip of $1+H$ frames into $1+H/4$ latent states, with $h^+=(h_{t+1},\dots,h_{t+H/4})$. In practice, we use 17-frame clips, each encoded into five latent states.

The LAM operates on these latents with an IDM and an FDM. Following UniVLA~\cite{BuQ-RSS-25} and DeFi~\cite{zhang2026disentangled}, we implement the IDM as a spatio-temporal transformer with a small set of learnable action queries. Given the pair $(h_t,h_{t+H/4})$ and the instruction $l$, IDM predicts $K$ continuous action tokens $\tilde z$. A vector-quantization (VQ) layer~\cite{van2017neural} replaces each token with its nearest entry in a codebook $\mathcal{C}=\{e_1,\dots,e_{|\mathcal{C}|}\}$. This yields the discrete latent action $z$. In practice, we set $K=4$ and the codebook size to $|\mathcal{C}|=16$. The IDM $p_\phi$ includes the VQ layer and is deterministic, so its conditional distribution is a point mass at the predicted latent action $z$. The FDM $g_\omega$ is implemented as a spatial transformer. It predicts the future latent state $\hat h_{t+H/4}=g_\omega(h_t,z,l)$ from the current state $h_t$, the latent action $z$, and the instruction $l$. Due to the discrete bottleneck of VQ, $z$ is encouraged to encode only the essential transition information for reconstructing the state change, i.e., the underlying action.
The LAM is trained with a reconstruction loss and two VQ losses~\cite{van2017neural}:
\begin{equation}\label{eq:lam_loss}
\begin{gathered}
  \mathcal{L}_{\mathrm{recon}}=\big\lVert \hat h_{t+H/4}-h_{t+H/4}\big\rVert_2^2,\\
  \mathcal{L}_{q}=\big\lVert \mathrm{sg}[\tilde z]-z\big\rVert_2^2,\quad
  \mathcal{L}_{\mathrm{commit}}=\big\lVert \tilde z-\mathrm{sg}[z]\big\rVert_2^2.
\end{gathered}
\end{equation}
Here, $\mathrm{sg}[\cdot]$ denotes the stop-gradient operator. The codebook loss $\mathcal{L}_{q}$ moves the codebook entries in $z$ toward $\tilde z$. The commitment loss $\mathcal{L}_{\mathrm{commit}}$ keeps $\tilde z$ close to $z$.

In parallel, the video DiT $p_\theta$ is fine-tuned with its flow-matching objective~\cite{lipman2022flow,liu2022flow}. Given the clean future latents $h^{+}$, a noise level $\sigma\in(0,1)$, and Gaussian noise $\epsilon\sim\mathcal{N}(\mathbf{0},\mathbf{I})$, the rectified-flow probability path gives the noisy latents $h^{+}_\sigma=(1-\sigma)\,h^{+}+\sigma\,\epsilon$. The DiT network $v_\theta$ regresses the conditional velocity $u=\epsilon-h^{+}$ of this path. The video loss is
\begin{equation}\label{eq:video_loss}
\mathcal{L}_{\mathrm{video}}=\mathbb{E}_{h^{+},\epsilon,\sigma}\Big[w(\sigma)\,\big\lVert v_\theta(h^{+}_\sigma,\sigma,h_t,l)-u\big\rVert_2^2\Big],
\end{equation}
where $w(\sigma)$ is a bell-shaped weight over noise levels. Appendix~A defines $w(\sigma)$ and the sampling of $\sigma$. We jointly optimize the LAM and the video world model with the combined objective
\begin{equation}\label{eq:stage1}
\mathcal{L}_{\mathrm{stage1}}=\lambda_{\mathrm{video}}\mathcal{L}_{\mathrm{video}}+\mathcal{L}_{\mathrm{recon}}+\mathcal{L}_{q}+\beta\,\mathcal{L}_{\mathrm{commit}},
\end{equation}
where $\lambda_{\mathrm{video}}=0.1$ and $\beta=0.25$ in experiments. We perform this joint pretraining on about 1,400 hours of robot and human videos from Open X-Embodiment~\cite{vuong2023open} and Ego4D~\cite{grauman2022ego4d} without any action labels.

This joint pretraining serves two purposes. First, fine-tuning the video world model adapts its pretrained dynamics knowledge to robotic manipulation. Second, training the LAM directly in the video world model's latent space allows it to learn action representations from the same latent transitions used for video prediction. This shared latent space removes the need for a learned alignment during downstream policy training.

\subsection{Stage 2: Action Fine-tuning}
\label{sec:stage2}

We adapt the pretrained video world model and LAM from Stage 1 to robot control using action-labeled demonstrations (Fig.~\ref{fig:method}, bottom). We fine-tune the video world model and train a new action head while keeping the VAE, text encoder, and LAM frozen. The action head uses the current observation, a future clip, and latent action to predict the action chunk $a=(a_t,\dots,a_{t+H-1})$.

Consistent with LingBot-VA~\cite{li2026causal} and Fast-WAM~\cite{yuan2026fast}, we implement the action head as a DiT with the same depth as the Wan2.2 video backbone and a smaller hidden dimension. The action head and the Wan2.2 DiT share self-attention in every layer. Action tokens attend to both action and video tokens, while video tokens attend only to other video tokens. Both branches cross-attend to the instruction tokens and a token obtained by linearly projecting the current proprioceptive state. Proprioceptive conditioning is introduced only at this stage and retained at inference; we omit it from the notation for simplicity. The action head also cross-attends to the latent-action tokens.

During training, the video backbone processes both a noisy and a clean version of each demonstration clip. The noisy version is used for the video loss in Eq.~\eqref{eq:video_loss} while the clean one provides video features for the action head through shared self-attention. For action flow matching, we sample a noise level $\sigma$ and Gaussian noise $\epsilon$ independently of the draws for the video loss. From the noisy chunk $a_\sigma=(1-\sigma)\,a+\sigma\,\epsilon$ and the conditioning inputs $c=(h_t,h^{+},z,l)$, the action head $v_\psi$ predicts the velocity $u_a=\epsilon-a$:
\begin{equation}\label{eq:action_loss}
\mathcal{L}_{\mathrm{action}}=\mathbb{E}_{a,\epsilon,\sigma}\Big[w(\sigma)\,\big\lVert v_\psi(a_\sigma,\sigma,c)-u_a\big\rVert_2^2\Big].
\end{equation}
The Stage 2 objective combines the video and action losses:
\begin{equation}\label{eq:stage2}
\mathcal{L}_{\mathrm{stage2}}=\mathcal{L}_{\mathrm{video}}+\mathcal{L}_{\mathrm{action}}.
\end{equation}

\subsection{Test-time Future Marginalization}
\label{sec:marginalize}
At test time, the action head is conditioned on an imagined future and on its latent action (Sec.~\ref{sec:stage2}). The video world model can imagine multiple futures for the same observation and instruction, each mapped to a latent action by the frozen IDM. Marginalizing over these futures gives the latent action policy $p(z\mid h_t,l)$, which can be approximated using their corresponding IDM outputs as follows.

\begin{lemma}[Future marginalization]\label{lem:marg}
Let $h^{+(1)},\dots,h^{+(N)}$ be i.i.d.\ imagined futures from the video world model $p_\theta(\cdot\mid h_t,l)$. Let $z^{(i)}$ be the predicted latent action of $p_\phi$ for $h^{+(i)}$. Let $\delta$ denote the Dirac delta function. Then
\begin{align}
p(z\mid h_t,l)
&\approx\frac{1}{N}\sum_{i=1}^{N}\delta\big(z-z^{(i)}\big).
\label{eq:marg_mc}
\end{align}
\end{lemma}
\begin{proof}
Starting from Eq.~\eqref{eq:proof_model_substitution}, we have
\begin{align}
p(z\mid h_t,l)
&=\int p_\phi(z\mid h_t,h^+,l)\,
             p_\theta(h^+\mid h_t,l)\,\mathrm{d}h^+
\nonumber\\
&=\mathbb{E}_{h^+\sim p_\theta(\cdot\mid h_t,l)}
   \big[p_\phi(z\mid h_t,h^+,l)\big]
\label{eq:proof_expectation}\\
&\approx\frac{1}{N}\sum_{i=1}^{N}
   p_\phi(z\mid h_t,h^{+(i)},l)
\label{eq:proof_monte_carlo}\\
&=\frac{1}{N}\sum_{i=1}^{N}\delta\big(z-z^{(i)}\big).
\label{eq:proof_point_mass}
\end{align}
We approximate the expectation in Eq.~\eqref{eq:proof_expectation} with the
Monte Carlo average in Eq.~\eqref{eq:proof_monte_carlo}.
Recall that the Dirac delta $\delta(z-z^{(i)})$ places unit mass at
$z=z^{(i)}$ and vanishes elsewhere.
Since the IDM is deterministic, each sample in
Eq.~\eqref{eq:proof_monte_carlo} is such a point mass, yielding
Eq.~\eqref{eq:proof_point_mass}.
\end{proof}

\paragraph{Minimum Bayes Risk decoding}
Lemma~\ref{lem:marg} gives a computable approximation to the latent action
policy using $N$ sampled futures. The next question is how to find the best
latent action. Minimum Bayes risk (MBR)
decoding~\cite{eikema2020map,kumar2004minimum} selects the candidate with the
lowest expected loss under a model distribution. We treat the unknown true
latent action as a draw from $p(z\mid h_t,l)$. We flatten each latent
action's embeddings into a vector and set the $\ell_2$
distance between these vectors as the loss. We estimate the expected loss
using the empirical distribution in Eq.~\eqref{eq:proof_point_mass}.

\begin{theorem}[Sample-based MBR decoding]\leavevmode\label{thm:mbr}%
Consider the latent action policy $p(z\mid h_t,l)$ and use the $\ell_2$
distance between embeddings as the loss. A minimum-risk decision among the
sampled latent actions is a medoid with index
\begin{equation}
  i^\star = \arg\min_{1\leq i\leq N}
  \sum_{j=1}^{N}\lVert z^{(i)}-z^{(j)}\rVert_2.
  \label{eq:mbr_medoid}
\end{equation}
\end{theorem}
\begin{proof}
The Bayes risk of a candidate latent action $\hat z$ is its expected loss
under the latent action policy $p(z\mid h_t,l)$.
\begin{align}
R(\hat z)
&=\mathbb{E}_{z\sim p(\cdot\mid h_t,l)}\big[\lVert\hat z-z\rVert_2\big]
\label{eq:mbr_expectation}\\
&=\int\lVert\hat z-z\rVert_2\,p(z\mid h_t,l)\,\mathrm{d}z
\label{eq:mbr_integral}\\
&\approx\frac{1}{N}\sum_{j=1}^{N}\int\lVert\hat z-z\rVert_2\,
   \delta\big(z-z^{(j)}\big)\,\mathrm{d}z
\label{eq:mbr_substitution}\\
&=\frac{1}{N}\sum_{j=1}^{N}\lVert\hat z-z^{(j)}\rVert_2.
\label{eq:mbr_empirical_risk}
\end{align}
The approximation in Eq.~\eqref{eq:mbr_substitution} follows by replacing
$p(z\mid h_t,l)$ with the empirical distribution Eq.\eqref{eq:marg_mc} from Lemma~\ref{lem:marg}.
By using the sifting property of the Dirac delta function, we obtain
Eq.~\eqref{eq:mbr_empirical_risk}.
The decision $\hat z$ ranges over the sampled latent actions $z^{(1)},\dots,z^{(N)}$.
For $\hat z=z^{(i)}$, Eq.~\eqref{eq:mbr_empirical_risk} gives
\begin{equation}
R\big(z^{(i)}\big)\approx\frac{1}{N}\sum_{j=1}^{N}\lVert z^{(i)}-z^{(j)}\rVert_2.
\label{eq:mbr_sample_risk}
\end{equation}
The factor $1/N$ is the same for every $i$.
Under this approximation, the index with the lowest risk is therefore $i^\star$ in Eq.~\eqref{eq:mbr_medoid}.
The sample $z^{(i^\star)}$ has the smallest sum of distances to all $N$ samples.
\end{proof}

\paragraph{Inference procedure}
For every action chunk, the video world model denoises $N$ independent noise samples in one batch into the imagined futures $h^{+(1)},\dots,h^{+(N)}$.
The IDM outputs the latent action $z^{(i)}$ of each imagined future $h^{+(i)}$.
We compute the medoid index $i^\star$ of Eq.~\eqref{eq:mbr_medoid} from the pairwise distances between the $N$ latent actions.
The action head then denoises the action chunk given $h_t$, the imagined future $h^{+(i^\star)}$, its latent action $z^{(i^\star)}$, and $l$.
For $N=1$, the procedure is the single-sample inference of Sec.~\ref{sec:stage2}.

\section{Experiments}
\label{sec:experiments}



Following UniVLA~\cite{BuQ-RSS-25}, in stage 1, we jointly pretrain the LAM and video world model using robot videos from 26 Open X-Embodiment~\cite{vuong2023open} datasets and egocentric human videos from Ego4D~\cite{grauman2022ego4d}. We pretrain for $100{,}000$ steps with a batch size of 256 and a learning rate of $10^{-4}$. 
After pretraining, we fine-tune MIRAI on LIBERO~\cite{liu2023libero}, CALVIN~\cite{mees2022calvin}, and real-world manipulation tasks and report task success rates. For LIBERO, we evaluate the model across all four suites and test its zero-shot generalization to LIBERO-plus~\cite{fei2026libero} without fine-tuning on LIBERO-plus data. For CALVIN, we evaluate in the challenging ABC→D setting. Unless otherwise specified, we sample $N=10$ imagined futures for test-time marginalization. Appendix A provides additional training details. 

\subsection{Performance on Simulation Benchmarks}

LIBERO evaluates robotic manipulation across four task suites covering spatial relations, objects, goals, and long-horizon tasks. We also evaluate out-of-distribution (OOD) generalization on LIBERO-Plus and CALVIN ABC$\rightarrow$D. LIBERO-Plus extends LIBERO with seven types of perturbations, including changes in camera viewpoint, background texture, and language instructions. CALVIN evaluates long-horizon control. In the ABC$\rightarrow$D setting, the policy is fine-tuned on environments ABC and evaluated in the unseen environment D. We report success rates for completing one to five consecutive tasks and the average number of tasks completed.


\paragraph{Main results on LIBERO}
As shown in Table~\ref{tab:libero_main}, MIRAI achieves the highest average success rate on LIBERO. Its average exceeds those of $\pi_{0.5}$, OpenVLA-OFT, and LingBot-VA. These methods pretrain on action-labeled data. This comparison shows that pretraining on videos without action labels can be competitive with pretraining on action-labeled data. On average, MIRAI also surpasses every other method with latent action pretraining. Among them, UniVLA, LaWAM, and VLA-JEPA learn latent actions in semantic feature spaces such as DINO~\cite{oquab2023dinov2,simeoni2025dinov3} or V-JEPA2~\cite{assran2025v}. Their policy backbones operate in different latent spaces. MIRAI instead trains its LAM in the VAE latent space of its video world model and keeps the frozen IDM during the policy fine-tuning and inference. This design requires no learned alignment between two latent spaces. The comparison suggests that a LAM can learn suitable latent actions inside a video world model with environment dynamics, without the need for strong object-centric priors from DINO or JEPA. Finally, MIRAI achieves the best results on LIBERO-Spatial and LIBERO-Goal. In both suites, the objects stay the same across tasks, and the instruction determines the target location or the goal. These results indicate strong instruction grounding: the imagined futures follow the instruction, and the actions are consistent with the imagined futures.
\begin{table}[!t]
\centering
\footnotesize
\caption{\textbf{Performance on LIBERO.} We compare VLA and WAM methods with ours on the four original LIBERO suites. Success rates (\%) are computed over 50 trials per task. LAP denotes latent action pretraining.}
\label{tab:libero_main}

\vspace{-0.2cm}
\newcommand{\best}[1]{\textbf{#1}}
\newcommand{\second}[1]{\underline{#1}}

\begin{adjustbox}{max width=\columnwidth}%
\setlength{\tabcolsep}{4.5pt}%
\setlength{\aboverulesep}{0pt}%
\setlength{\belowrulesep}{0pt}%

\renewcommand{\arraystretch}{1.15}%

\begin{tabular}{l c cccc c}
\toprule
\multirow{2}{*}{\textbf{Method}} & \multirow[c]{2}{*}{\textbf{LAP}}
& \multicolumn{4}{c}{\textbf{LIBERO}}
& \multirow{2}{*}{\textbf{Avg.}} \\
\cmidrule(lr){3-6}

& & Spatial & Object & Goal & Long
& \\
\midrule
\rowcolor{navyblue!5}
\multicolumn{7}{l}{\textcolor{black}{\textit{VLA Methods}}} \\

OpenVLA~\cite{kim2024openvla} &
& 84.7 & 88.4 & 79.2 & 53.7 & 76.5 \\

OpenVLA-OFT~\cite{kim2025fine} & 
& 97.6 & 98.4 & 97.9 & 94.5 & 97.1 \\

$\pi_{0.5}$~\cite{intelligence2025pi_} & 
& 98.8 & 98.2 & 98.0 & 92.4 & 96.9 \\

LAPA~\cite{ye2025latent} & \cmark
& 73.8 & 74.6 & 58.8 & 55.4 & 65.7 \\

UniVLA~\cite{BuQ-RSS-25} & \cmark
& 96.5 & 96.8 & 95.6 & 92.0 & 95.2 \\

villa-X~\cite{chen2026villa} & \cmark
& 97.5 & 97.0 & 91.5 & 74.5 & 90.1 \\

LatBot~\cite{li2025latbot} & \cmark
& 99.0 & 98.8 & \textbf{98.6} & 95.4 & 98.0 \\

VLA-JEPA~\cite{sun2026vla} & \cmark
& 96.2 & 99.6 & 97.2 & 95.8 & 97.2 \\
\midrule
\rowcolor{navyblue!5}
\multicolumn{7}{l}{\textcolor{black}{\textit{WAM Methods}}} \\


VPP~\cite{pmlr-v267-hu25g} & 
& 85.0 & 95.0 & 92.0 & 91.5 & 90.9 \\


EnerVerse~\cite{huang2026enerverse} & 
& 92.1 & 93.2 & 78.1 & 73.0 & 84.1 \\


Fast-WAM~\cite{yuan2026fast} & 
& 98.2 & \textbf{100.0} & 97.0 & 95.2 & 97.6 \\

Light-WAM~\cite{li2026lightwamefficientworldaction} & 
& 98.2 & 99.6 & 97.8 & 93.0 & 97.2 \\

LingBot-VA~\cite{li2026causal} & 
& 98.5 & 99.6 & 97.2 & \textbf{98.5} & 98.5 \\

HiMem-WAM~\cite{sun2026himem} & \cmark
& 98.2 & \underline{99.8} & \underline{98.4} & 94.5 & 97.7 \\



Motus~\cite{bi2026motus} & \cmark
& 96.8 & \underline{99.8} & 96.6 & \underline{97.6} & 97.7 \\

CoWVLA~\cite{yang2026chain} & \cmark
& 97.2 & 97.8 & 94.6 & 92.8 & 95.6 \\

TS-WAM~\cite{yin2026ts} & \cmark
& 97.2 & \underline{99.8} & 97.6 & 93.4 & 97.0 \\

LaWAM~\cite{chen2026lawam} & \cmark
& \underline{99.4} & 99.6 & \underline{98.4} & 97.0 & \underline{98.6} \\
\midrule

MIRAI (Ours) & \cmark
& \textbf{99.6} & 99.6 & \textbf{98.6} & 97.4 & \textbf{98.8} \\

\bottomrule
\end{tabular}%
\end{adjustbox}
\end{table}

\paragraph{Zero-shot results on LIBERO-plus}
As shown in Table~\ref{tab:liberoplus}, MIRAI achieves the best overall success rate of 79.3\% on LIBERO-Plus without further fine-tuning. It exceeds those of all other methods with latent action pretraining. We attribute this result to two factors. First, MIRAI pretrains its LAM on large-scale video data. The resulting latent actions describe the coarse direction of motion, and this direction may remain stable under visual perturbations. Second, future marginalization contributes. MIRAI samples multiple imagined futures, and MBR decoding yields the latent action with the minimum risk. This latent action reflects the agreement across imagined futures, so it removes part of the effect of the perturbations. Compared with a single imagined future, $N=10$ futures improve the overall success rate by 1.6 percentage points and the success rate under background changes by 6.1 percentage points. However, MIRAI leads only under language, noise, and layout perturbations. Background change remains its weakest category. A possible reason is the action head. The latent action provides the coarse direction of motion. MIRAI trains the action head only on LIBERO demonstrations with a fixed background for each scene, so a new background can disturb the precise control.
\begin{table}[t]
\centering
\footnotesize
\caption{\textbf{Zero-shot results on LIBERO-Plus.} Success rates (\%) of MIRAI are computed over 10,030 tasks with one trial per task. LAP denotes latent action pretraining. The Fast-WAM results are taken from the reproduction in LAWA~\cite{li2026latent}.}
\label{tab:liberoplus}
\begin{adjustbox}{max width=\columnwidth}%
\setlength{\tabcolsep}{3pt}%
\setlength{\aboverulesep}{0pt}%
\setlength{\belowrulesep}{0pt}%
\renewcommand{\arraystretch}{1.25}%
\begin{tabular}{l c ccccccc c}
\toprule
\textbf{Method} & \textbf{LAP} & Cam. & Robot & Light & Bg. & Lang. & Noise & Layout & \textbf{Overall} \\
\midrule
\rowcolor{navyblue!5}
\multicolumn{10}{l}{\textcolor{black}{\textit{VLA Methods}}} \\
OpenVLA~\cite{kim2024openvla} & & 0.8 & 3.5 & 8.1 & 34.8 & 23.0 & 15.2 & 28.5 & 15.6 \\
OpenVLA-OFT~\cite{kim2025fine} & & 56.4 & 31.9 & 88.7 & \textbf{93.3} & \underline{79.5} & 75.8 & 74.2 & 69.6 \\

WorldVLA~\cite{cen2025worldvla} & & 0.1 & 27.9 & 43.7 & 17.1 & 41.6 & 10.9 & 38.0 & 25.0 \\
$\pi_0$~\cite{black2024pi_0} & & 13.8 & 6.0 & 85.0 & 81.4 & 58.8 & 79.0 & 68.9 & 53.6 \\
UniVLA~\cite{BuQ-RSS-25} & \cmark & 1.8 & 46.2 & 69.0 & 81.0 & 69.6 & 21.2 & 31.9 & 42.9 \\
\midrule
\rowcolor{navyblue!5}
\multicolumn{10}{l}{\textcolor{black}{\textit{WAM Methods}}} \\
Fast-WAM~\cite{yuan2026fast} & & 24.9 & 50.7 & 89.2 & 62.3 & 76.9 & 58.0 & 67.7 & 60.0 \\
LAWA~\cite{li2026latent} & \cmark & 69.2 & \textbf{66.7} & \textbf{96.2} & 64.5 & 62.8 & \underline{85.5} & 78.6 & 74.4 \\
HiMem-WAM~\cite{sun2026himem} & \cmark & \textbf{78.2} & 38.1 & 92.2 & 91.0 & 76.6 & 80.7 & 74.9 & \underline{76.0} \\
TS-WAM~\cite{yin2026ts} & \cmark & 50.5 & 60.1 & \underline{94.4} & \underline{91.5} & 77.5 & 76.1 & \underline{79.6} & 75.7 \\
\midrule
MIRAI (Ours) & \cmark & \underline{70.6} & \underline{61.0} & 92.8 & 57.9 & \textbf{93.3} & \textbf{92.1} & \textbf{84.7} & \textbf{79.3} \\
\bottomrule
\end{tabular}%
\end{adjustbox}
\end{table}

\paragraph{Main results on CALVIN ABC$\rightarrow$D}
As shown in Table~\ref{tab:calvin}, MIRAI achieves the highest average task length, narrowly ahead of VPP. CALVIN is the most difficult benchmark in our evaluation. It jointly evaluates out-of-distribution generalization and long-horizon control. MIRAI achieves the best success rates on the first three tasks. This lead therefore indicates strong generalization to the unseen environment D. However, MIRAI ranks slightly behind VPP on the fourth and fifth tasks, despite its higher average task length. A possible reason is the short clip length. Both training stages use clips of 17 frames to limit the training cost. The IDM therefore captures only the dynamics within 16 frames. A longer clip may improve the later tasks of a chain, and we leave this extension to future work. 
\begin{table}[t]
\centering
\footnotesize
\caption{\textbf{Performance on CALVIN ABC-D.} We report success rates (\%) for completing 1--5 consecutive tasks and the average completed task length. MIRAI is evaluated on 1,000 rollouts. LAP denotes latent action pretraining.}
\label{tab:calvin}
\vspace{-0.2cm}
\begin{adjustbox}{max width=\columnwidth}%
\setlength{\tabcolsep}{3pt}%
\setlength{\aboverulesep}{0pt}%
\setlength{\belowrulesep}{0pt}%
\renewcommand{\arraystretch}{1.25}%
\begin{tabular}{l c ccccc c}
\toprule
\textbf{Method} & \textbf{LAP} & 1 & 2 & 3 & 4 & 5 & \textbf{Avg. Len.} \\
\midrule
\rowcolor{navyblue!5}
\multicolumn{8}{l}{\textcolor{black}{\textit{VLA Methods}}} \\
OpenVLA~\cite{kim2024openvla} & & 91.3 & 77.8 & 62.0 & 52.1 & 43.5 & 3.27 \\
$\pi_{0.5}$~\cite{intelligence2025pi_} & & 94.8 & 87.4 & 78.2 & 71.7 & 64.3 & 3.97 \\
UniVLA~\cite{BuQ-RSS-25} & \cmark & 95.5 & 85.8 & 75.4 & 66.9 & 56.5 & 3.80 \\
\midrule
\rowcolor{navyblue!5}
\multicolumn{8}{l}{\textcolor{black}{\textit{WAM Methods}}} \\
SuSIE~\cite{black2024zero} & & 87.0 & 69.0 & 49.0 & 38.0 & 26.0 & 2.69 \\
GR-1~\cite{wu2024unleashing} & & 85.4 & 71.2 & 59.6 & 49.7 & 40.1 & 3.06 \\
CLOVER~\cite{bu2024closed} & & 96.0 & 83.5 & 70.8 & 57.5 & 45.4 & 3.53 \\
Seer~\cite{tian2025predictive} & & 94.4 & 87.2 & 79.9 & 72.2 & 64.3 & 3.98 \\
VPP~\cite{pmlr-v267-hu25g} & & 96.5 & 90.9 & \textbf{86.6} & \textbf{82.0} & \textbf{76.9} & \underline{4.33} \\
LaDi-WM~\cite{huang2025ladi} & & 92.7 & 83.1 & 72.1 & 61.2 & 54.1 & 3.63 \\
AffordanceWAM~\cite{you2026affordancewamaffordanceawarejointworldaction} & & 96.1 & \underline{92.8} & \underline{85.5} & 77.8 & 69.5 & 4.22 \\
CoWVLA~\cite{yang2026chain} & \cmark & \underline{96.8} & 91.2 & 84.4 & 77.9 & 70.8 & 4.21 \\
\midrule
MIRAI (Ours) & \cmark & \textbf{99.1} & \textbf{93.6} & \textbf{86.6} & \underline{80.3} & \underline{74.1} & \textbf{4.34} \\
\bottomrule
\end{tabular}%
\end{adjustbox}
\vspace{-0.4cm}
\end{table}

\subsection{Real-World Experiments}

\begin{figure}[t]
\centering
\begin{minipage}[t]{0.47\columnwidth}\centering
{\footnotesize\textbf{Table Cleanup}}\par\vspace{3pt}
\begin{subfigure}{\linewidth}\centering\includegraphics[width=\linewidth]{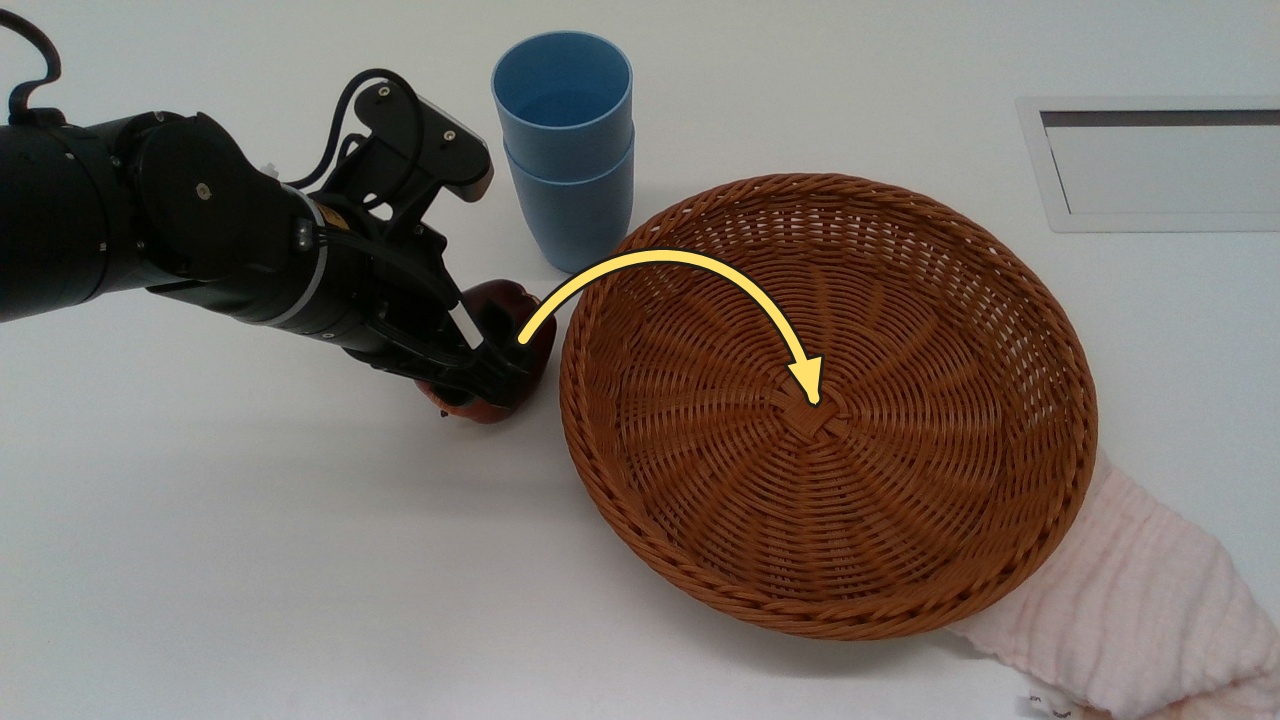}\caption{Apple}\end{subfigure}\par\vspace{2pt}
\begin{subfigure}{\linewidth}\centering\includegraphics[width=\linewidth]{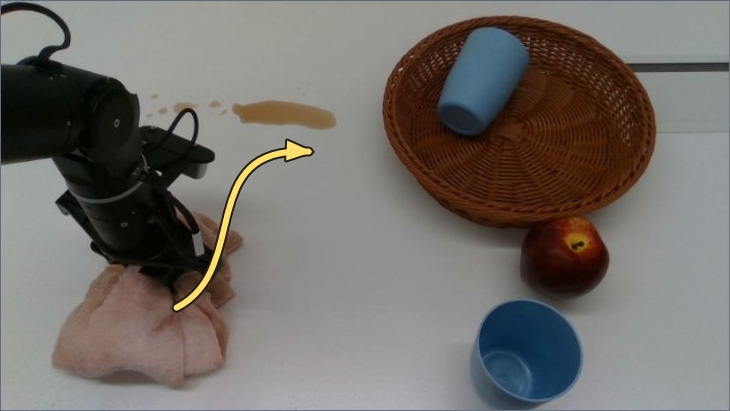}\caption{Wipe}\end{subfigure}\par\vspace{2pt}
\begin{subfigure}{\linewidth}\centering\includegraphics[width=\linewidth]{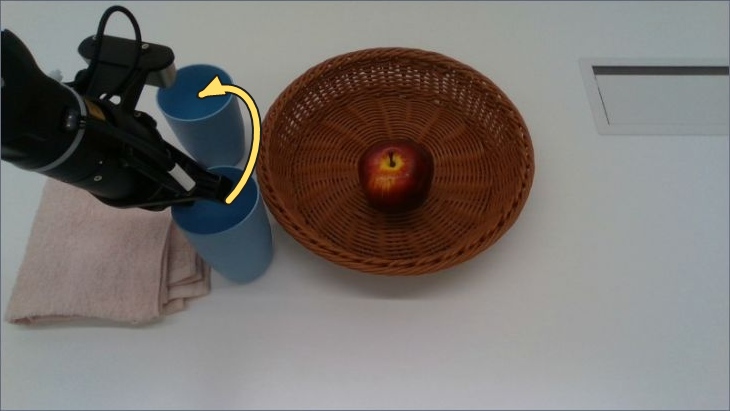}\caption{Stack}\end{subfigure}
\end{minipage}%
\hfill\vrule\hfill
\begin{minipage}[t]{0.47\columnwidth}\centering
{\footnotesize\textbf{Breakfast Preparation}}\par\vspace{3pt}
\begin{subfigure}{\linewidth}\centering\includegraphics[width=\linewidth]{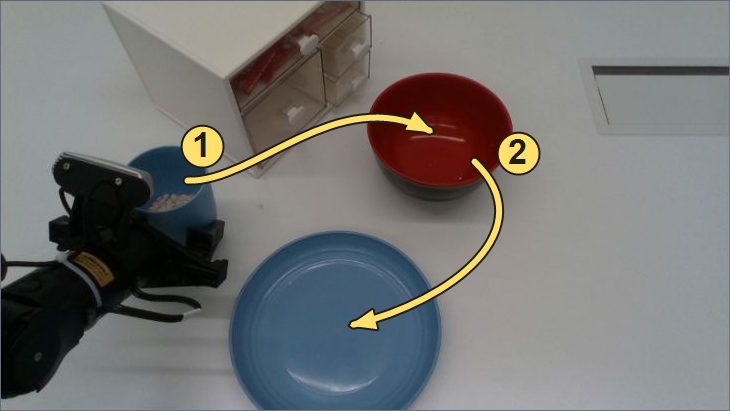}\caption{Pour}\end{subfigure}\par\vspace{2pt}
\begin{subfigure}{\linewidth}\centering\includegraphics[width=\linewidth]{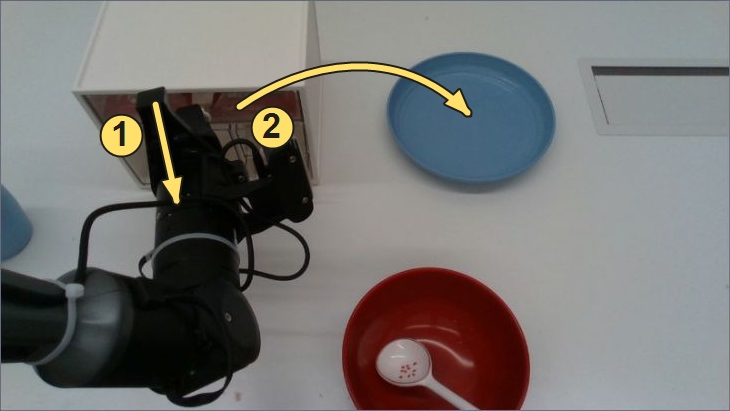}\caption{Drawer}\end{subfigure}\par\vspace{2pt}
\begin{subfigure}{\linewidth}\centering\includegraphics[width=\linewidth]{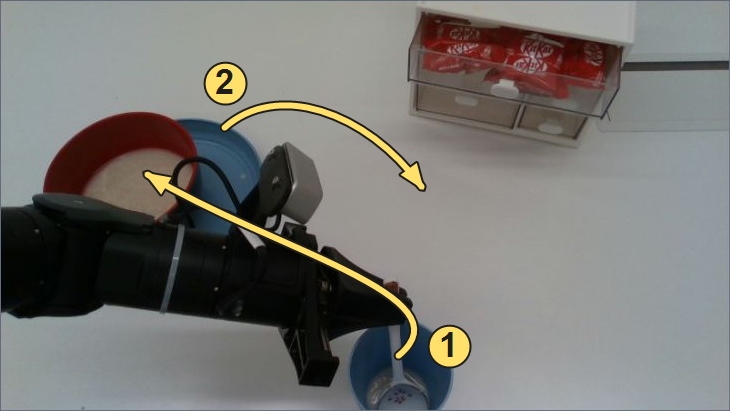}\caption{Spoon}\end{subfigure}
\end{minipage}
\caption{\textbf{Illustration of our real-world tasks.} The left column shows the three tasks of the table-cleaning scenario. The right column shows the three tasks of the breakfast-preparation scenario.}
\label{fig:real_tasks}
\end{figure}

We conduct real-world experiments using an AgileX PiPER arm equipped with an Orbbec Dabai DC1 camera on the wrist and an Intel RealSense D435 camera providing a third-person view. As shown in Fig.~\ref{fig:real_tasks}, we design six household tasks across two scenarios, covering precise grasping, deformable-object manipulation, and long-horizon execution. The table-cleaning scenario includes placing an apple into a basket, stacking cups, and wiping a coffee stain off the table with a towel. The breakfast-preparation scenario comprises three long-horizon tasks: pouring cereal into a bowl and then placing the bowl on a plate; opening a drawer, retrieving chocolate, and placing it on a plate; and taking a spoon from a cup, placing it into a bowl, and moving the bowl to the center of the table. We collect 900 teleoperated trajectories, with 150 trajectories per task. After preprocessing, the dataset contains approximately 4.6 hours of trajectories sampled at 10 Hz. To train and evaluate the policy under varying initial conditions, we randomly adjust object positions and states before recording each demonstration and before each test rollout.

\paragraph{Results and analysis}
Table~\ref{tab:scene_ab} presents our real-world results, with MIRAI performing best overall. On the simpler table-cleanup tasks, MIRAI outperforms Fast-WAM across all three tasks and performs comparably to $\pi_{0.5}$ on Apple and Wipe, although it falls behind $\pi_{0.5}$ on Stack. The advantage becomes more pronounced on the challenging long-horizon tasks. Both baselines frequently spill cereal onto the table or get stuck while reaching for the drawer, producing repeated back-and-forth movements. MIRAI is less prone to these failures and completes the tasks more reliably. We attribute this advantage to future marginalization, which identifies the latent action that best reflects agreement across multiple imagined futures. This agreement can help MIRAI avoid acting on a single erroneous imagined future.

MIRAI still has room for improvement in precise placement and grasping. During cup stacking, premature gripper release can cause the cup to topple. This may be because the cup blocks the wrist camera’s view, while the third-person camera’s viewing angle makes it difficult to judge whether the cups are properly aligned. Occasional failures to grasp the spoon may instead stem from insufficient visual detail: the spoon inside the cup occupies only a small region of the combined two-view input, making its position and orientation difficult to resolve. See Appendix B for real-world robot demonstrations.
\begin{table}[t]
\centering
\footnotesize
\caption{\textbf{Performance on real-world tasks.} We evaluate on an AgileX PiPER arm across six tasks in two scenarios. Success rates (\%) are computed over 20 trials per task.}
\label{tab:scene_ab}
\begin{adjustbox}{max width=\columnwidth}%
\setlength{\tabcolsep}{3.2pt}%
\setlength{\aboverulesep}{0pt}%
\setlength{\belowrulesep}{0pt}%
\renewcommand{\arraystretch}{1.25}%
\begin{tabular}{c|ccc|ccc|c}
\toprule
\multirow{2}{*}{\textbf{Method}} & \multicolumn{3}{c|}{\textbf{Table Cleanup}} & \multicolumn{3}{c|}{\textbf{Breakfast Preparation}} & \multirow{2}{*}{\textbf{Avg.}} \\
\cmidrule(lr){2-4}\cmidrule(lr){5-7}
& Apple & Wipe & Stack & Pour & Drawer & Spoon & \\
\midrule
$\pi_{0.5}$~\cite{intelligence2025pi_} & \textbf{100.0} & \underline{85.0} & \textbf{100.0} & \underline{80.0} & \underline{60.0} & \underline{70.0} & \underline{82.5} \\
Fast-WAM~\cite{yuan2026fast} & \underline{95.0} & 70.0 & 60.0 & 65.0 & \underline{60.0} & \underline{70.0} & 70.0 \\
\midrule
MIRAI (Ours) & \textbf{100.0} & \textbf{90.0} & \underline{85.0} & \textbf{90.0} & \textbf{70.0} & \textbf{75.0} & \textbf{85.0} \\
\bottomrule
\end{tabular}%
\end{adjustbox}
\end{table}

\subsection{Ablation and Analysis}
\begin{figure}[t]
\centering
\includegraphics[width=\columnwidth]{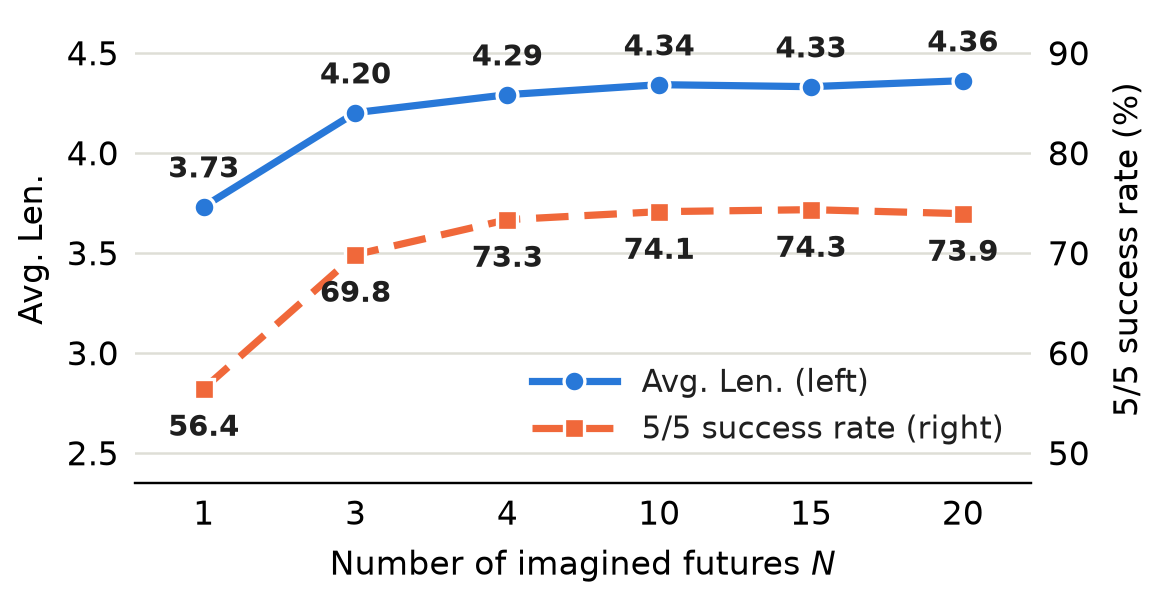}
\caption{\textbf{Effect of the number of imagined futures $N$ on CALVIN ABC-D.} The left axis shows the average task length. The right axis shows the success rate of completing all five tasks.}
\label{fig:calvin_num_futures}
\end{figure}

\paragraph{Q1: How does performance vary with different number of imagined futures}
This ablation isolates the effect of future marginalization at test time. We keep the trained MIRAI checkpoint fixed and vary only the number of imagined futures $N$ on CALVIN ABC$\rightarrow$D. The setting $N=1$ is single-future inference without marginalization.  As shown in Fig.~\ref{fig:calvin_num_futures}, marginalizing over just three imagined futures raises the average number of consecutive tasks completed from 3.73 to 4.20. MIRAI achieves its highest average task length at $N=20$, only slightly above the performance achieved at $N=10$. One possible explanation is that a few diverse futures already give MBR decoding enough evidence to avoid selecting outlying latent actions that may lead to risky action sequences. Since the inference cost grows with $N$, we use $N=10$ in the main CALVIN evaluation as a trade-off between success rate and cost.

\paragraph{Q2: How does marginalization compare with random selection}
We isolate the selection rule on CALVIN ABC$\rightarrow$D by keeping the trained MIRAI checkpoint fixed and sampling $N=10$ imagined futures for both variants. Random selection chooses one sampled future and its associated latent action, whereas MIRAI uses MBR decoding to select the latent-action medoid. Table~\ref{tab:calvin_selection} shows that random selection performs poorly, particularly on longer task sequences. This suggests that sampling multiple futures alone is insufficient without a suitable selection rule.

\begin{table}[t]
\centering
\footnotesize
\caption{\textbf{Effect of the selection rule on CALVIN ABC-D.} Both variants use $N=10$ imagined futures.}
\label{tab:calvin_selection}
\begin{adjustbox}{max width=\columnwidth}
\setlength{\tabcolsep}{3pt}
\renewcommand{\arraystretch}{1.15}
\begin{tabular}{lccccc c}
\toprule
Selection & 1 & 2 & 3 & 4 & 5 & Avg. Len. \\
\midrule
Random selection & 91.5 & 78.5 & 68.2 & 59.2 & 48.4 & 3.46 \\
MBR decoding & \textbf{99.1} & \textbf{93.6} & \textbf{86.6} & \textbf{80.3} & \textbf{74.1} & \textbf{4.34} \\
\bottomrule
\end{tabular}
\end{adjustbox}
\end{table}

\begin{figure}[t]
\centering
\includegraphics[width=\columnwidth]{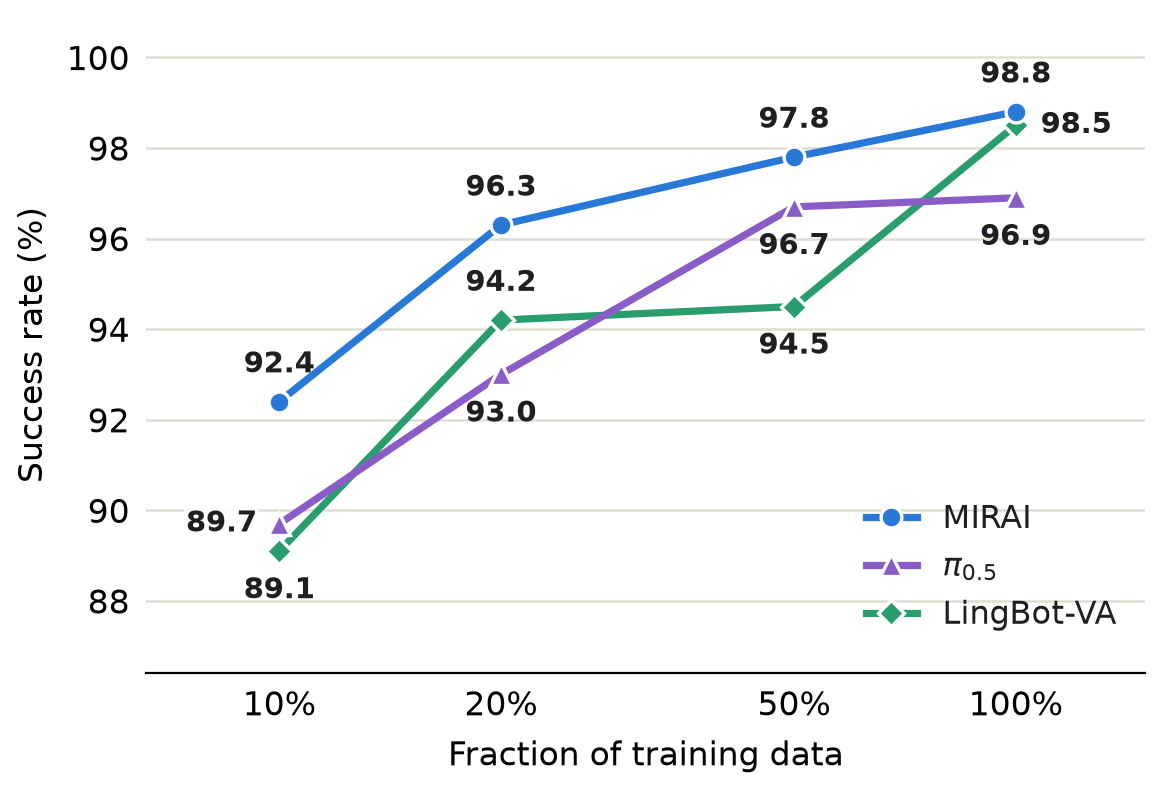}
\caption{\textbf{Success rate on LIBERO with limited training data.} 
}
\label{fig:data_efficiency}
\end{figure}

\paragraph{Q3: How data-efficient is MIRAI during fine-tuning}
As shown in Fig.~\ref{fig:data_efficiency}, we evaluate data efficiency on LIBERO by fine-tuning with $10\%$, $20\%$, and $50\%$ of the action-labeled expert trajectories. In the $10\%$ setting, we use only 5 trajectories per task, totaling 200 across the four LIBERO suites. We compare MIRAI with LingBot-VA and $\pi_{0.5}$, both pretrained on large-scale action-labeled datasets. LingBot-VA and $\pi_{0.5}$ follow their official LIBERO recipe. These results suggest that the latent actions learned from video without action labels help MIRAI adapt to downstream robot control with limited action supervision. Across the three reduced-data settings, most of MIRAI's lead over LingBot-VA and $\pi_{0.5}$ comes from LIBERO-Long, showing that MIRAI remains effective on challenging long-horizon tasks even with limited fine-tuning data.

\begin{figure}[t]
\centering
\includegraphics[width=\columnwidth]{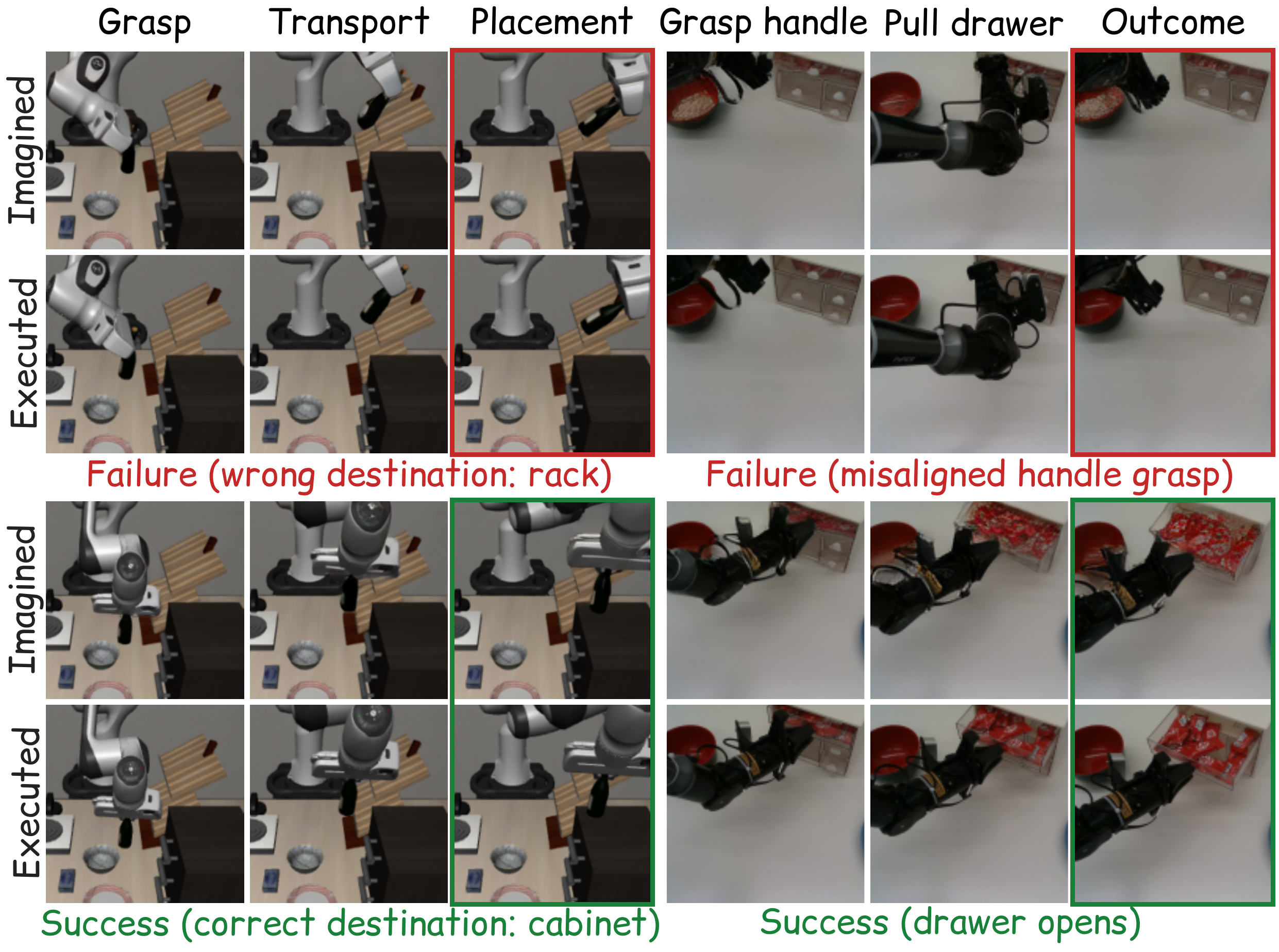}
\caption{\textbf{Imagined futures and executed behavior in simulation and the real world.} Left: ``put the wine bottle on top of the cabinet.'' Right: ``open the drawer, take out the chocolate, and place it on the plate''.}
\label{fig:imagined_executed}
\end{figure}

\paragraph{Q4: How do errors in imagined futures affect execution}
Fig.~\ref{fig:imagined_executed} contrasts failed and successful rollouts in simulation and the real world. In simulation, the failed rollout places the bottle on the rack in both imagination and execution, whereas the successful rollout reaches the specified cabinet. In the real-world case, the imagined grasp is misaligned with the drawer handle, and execution fails to open the drawer. The successful rollout instead shows an aligned handle grasp followed by drawer opening. These cases illustrate how incorrect imagined futures can propagate to control. Agreement between imagination and execution therefore does not by itself imply task success, motivating marginalization over multiple futures to reduce reliance on a single erroneous prediction.

\section{Conclusion, Limitations, and Future Work}

We present MIRAI, a latent world-action model that learns latent actions from action-free video and marginalizes over multiple latent futures for action generation. In robotic manipulation experiments, MIRAI beats both supervised baselines like $\pi_{0.5}$, as well as latent action learning methods based on VLAs and WAMs. On CALVIN ABC$\rightarrow$D, future marginalization exhibits clear advantages over a single future. Due to limit on compute resources, MIRAI is pretrained on only around 1,400 hours of video. It would be interesting to see the scaling effect of MIRAI by expanding the pretraining data to cover more diverse objects, environments, and motions. The inference speed is also an issue: 0.85s per action chunk with a single future and 2.7s at $N=5$ and 5.1s at $N=10$ with future marginalization. Future work could use a distilled video model to predict futures in fewer steps.

{
    \small
    \bibliographystyle{ieeenat_fullname}
    \bibliography{main}
}

\renewcommand{\maketitlesupplementary}{%
   \newpage
   \twocolumn[%
        \centering
        \Large
        \textbf{Appendix}\par
        \vspace{1.0em}
   ]%
}
\makeatletter
\let\orig@setcounter\setcounter
\renewcommand{\setcounter}[2]{%
    \def\@tempa{#1}\def\@tempb{page}%
    \ifx\@tempa\@tempb
        \global\let\setcounter\orig@setcounter
    \else
        \orig@setcounter{#1}{#2}%
    \fi
}
\makeatother
\clearpage
\setcounter{page}{1}
\maketitlesupplementary

\appendix
\section{Training Details}
\label{app:training_details}

\paragraph{Noise levels and loss weights}
Both training stages use the noise-level shift and the loss weight of the Wan2.2 training code in DiffSynth-Studio. A noise level is $\sigma=s\tau/(1+(s-1)\tau)$ with shift $s$. In Stage~1, $\tau$ is drawn uniformly from $\{k/1000\}_{k=1}^{1000}$ with $s=5$. In Stage~2, $\tau\sim\mathcal{U}[0,1)$, with $s=5$ for the video loss and $s=1$ for the action loss. The loss weight is
\begin{equation}
w(\sigma)=\frac{1}{C_s}\Big(e^{-2(\sigma-1/2)^2}-e^{-1/2}\Big).
\end{equation}
It peaks at $\sigma=1/2$ and vanishes at $\sigma=0$ and $\sigma=1$. The constant $C_s$ sets the mean weight over the 1000 noise levels given by $\tau\in\{k/1000\}_{k=1}^{1000}$ to one ($C_5\approx0.189$, $C_1\approx0.249$).

\subsection{Stage 1: Latent Action Pretraining}
\label{app:train_stage1}

\paragraph{Data}
The pretraining mixture contains 26 Open X-Embodiment datasets and four Ego4D splits.
This mixture is the UniVLA mixture without its navigation datasets.
Each sample is a clip of 17 consecutive frames.

\paragraph{Model and schedule}
The IDM and the FDM each have 12 transformer blocks with a width of 768 and 12 attention heads.
Each codebook entry has 128 dimensions.
We pretrain for 100,000 steps with a global batch size of 256.
We use AdamW with a constant learning rate of $10^{-4}$ and a weight decay of 0.01.
Stage 1 runs in bf16 mixed precision with gradient checkpointing in the video DiT.

\subsection{Stage 2: Action Fine-tuning}
\label{app:train_stage2}

\paragraph{Inputs}
Each Stage 2 frame places the third-person view and the wrist view side by side.
Each view is resized to $224\times224$.
A frame therefore has $224\times448$ pixels.
Clips have 17 frames, and each action chunk has $H=16$ actions.
The frozen LAM reads only the third-person view.
The IDM takes the first and last latent states of this encoding.
In training, this conversion is applied to the demonstration clip.
At test time, we decode each imagined clip with the video VAE and extract the third-person view from each decoded frame. We re-encode the resulting single-view clip and feed its first and last latent states to the frozen IDM to infer a candidate latent action.
The proprioceptive state has 8 dimensions on LIBERO, 15 on CALVIN, and 7 on the real robot.
Text inputs are padded or truncated to 128 tokens.

\paragraph{Action head}
The action head has 30 layers and a hidden size of 1024.
We initialize it from the Stage 1 video DiT following LingBot-VA~\cite{li2026causal} and Fast-WAM~\cite{yuan2026fast}.
Each weight tensor is linearly interpolated to the smaller shape.
The weights are rescaled by the square root of the ratio of input dimensions.
A linear layer maps the latent action to $K=4$ tokens for the cross-attention of the action head.

\paragraph{Optimization}
All Stage 2 runs use AdamW with $\beta_1=0.9$, $\beta_2=0.95$, and a weight decay of 0.01.
The learning rate warms up linearly to $10^{-4}$ over the first 5\% of the steps.
It then follows a cosine decay to $10^{-6}$.
No gradient clipping is applied.
Training runs in bf16 mixed precision with DeepSpeed ZeRO-2 and gradient checkpointing.
Table~\ref{tab:stage2_settings} lists the settings of each benchmark.

\begin{table}[t]
\centering
\footnotesize
\caption{\textbf{Stage 2 settings.} The CALVIN checkpoint is taken after 3 of the 6 epochs of its cosine schedule.}
\label{tab:stage2_settings}
\setlength{\tabcolsep}{4pt}
\begin{tabular*}{\columnwidth}{@{\extracolsep{\fill}}lccc@{}}
\toprule
 & LIBERO & CALVIN & Real-World \\
\midrule
Proprioceptive state dim. & 8 & 15 & 7 \\
Global batch size & 128 & 256 & 128 \\
Schedule length (steps) & 21,700 & 25,122 & 20,000 \\
Steps of the used checkpoint & 21,700 & 12,561 & 20,000 \\
Noisy conditioning clip & 0\% & 50\% & 50\% \\
First-frame-only samples & 20\% & 0\% & 0\% \\
Image augmentation & \cmark & -- & -- \\
Executed actions per re-plan & 10 & 10 & 10 \\
\bottomrule
\end{tabular*}
\end{table}

\paragraph{Benchmark-specific settings}
On LIBERO, we train one model on all four suites for 10 epochs.
For 20\% of the training samples, the action head attends only to the first frame of the clip.
The latent action is still given for these samples.
We also augment the third-person view of each LIBERO clip.
A random crop and a color jitter are each applied with probability 0.5.
The crop keeps at least 90\% of the image and shifts it by at most 8\%.
A Gaussian blur and Gaussian noise are each applied with probability 0.3.
All frames of a clip share one draw.
The frozen LAM reads the augmented clip.
On CALVIN, we train on the ABC training split with a cosine schedule over 6 epochs.
We evaluate the checkpoint after 3 epochs.
We use this earlier checkpoint to avoid overfitting to environments A, B, and C.
The evaluation runs in the unseen environment D.
On CALVIN and the real robot, half of the training samples replace the clean copy of the clip with a noisy copy.
Its noise level is drawn as for the video loss.
Its first frame stays clean.
On the real robot, each action contains the absolute positions of the six arm joints and a gripper command at 10~Hz.

\section{Real-World Rollouts}
\label{app:real_world_demos}

Figures~\ref{fig:rw_rollouts_cleanup} and~\ref{fig:rw_rollouts_breakfast} show rollouts of MIRAI and $\pi_{0.5}$ on the six real-world tasks.

\newcommand{\rwok}{\textcolor{ForestGreen}{\cmark}}
\newcommand{\rwfail}{\textcolor{BrickRed}{\xmark}}

\begin{figure*}[p]
\centering
\footnotesize
\setlength{\tabcolsep}{0pt}
\begin{tabular}{@{}>{\centering\arraybackslash}m{0.022\textwidth}@{}m{0.978\textwidth}@{}}
\multicolumn{2}{@{}l@{}}{\textbf{Apple.} \textit{``put the apple into the basket''}} \\[1pt]
\rotatebox{90}{MIRAI \rwok} & \includegraphics[width=\linewidth]{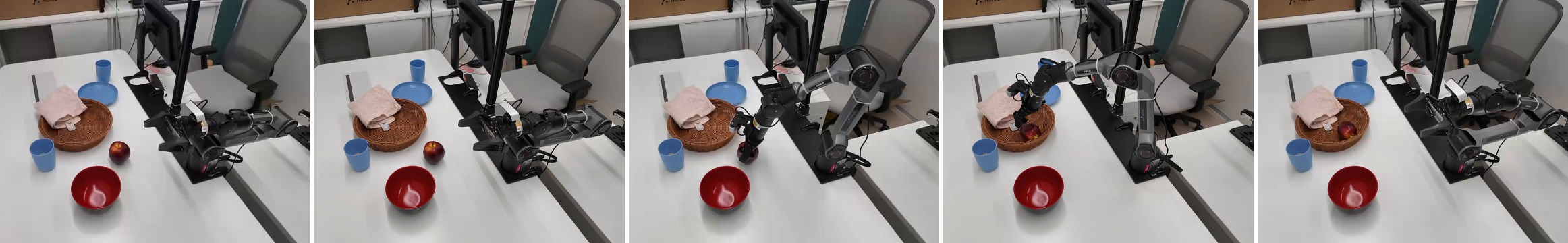} \\[1pt]
\rotatebox{90}{$\pi_{0.5}$ \rwok} & \includegraphics[width=\linewidth]{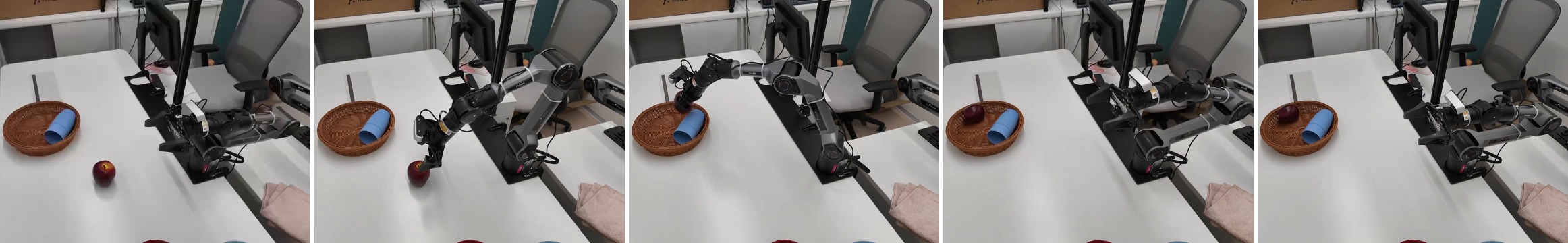} \\[6pt]
\multicolumn{2}{@{}l@{}}{\textbf{Wipe.} \textit{``wipe the stain off the table with the towel''}} \\[1pt]
\rotatebox{90}{MIRAI \rwok} & \includegraphics[width=\linewidth]{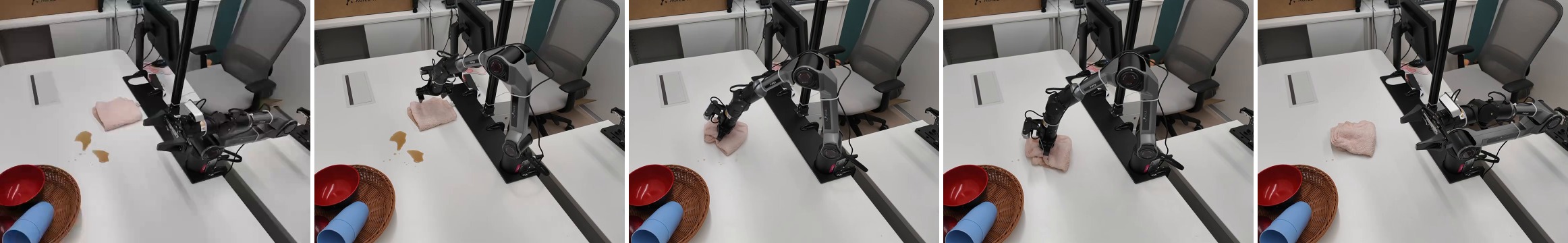} \\[1pt]
\rotatebox{90}{$\pi_{0.5}$ \rwok} & \includegraphics[width=\linewidth]{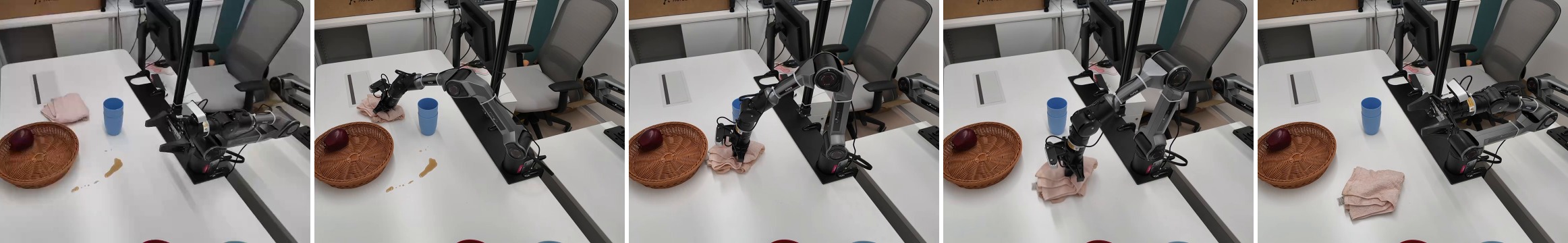} \\[6pt]
\multicolumn{2}{@{}l@{}}{\textbf{Stack.} \textit{``stack the cups''}} \\[1pt]
\rotatebox{90}{MIRAI \rwok} & \includegraphics[width=\linewidth]{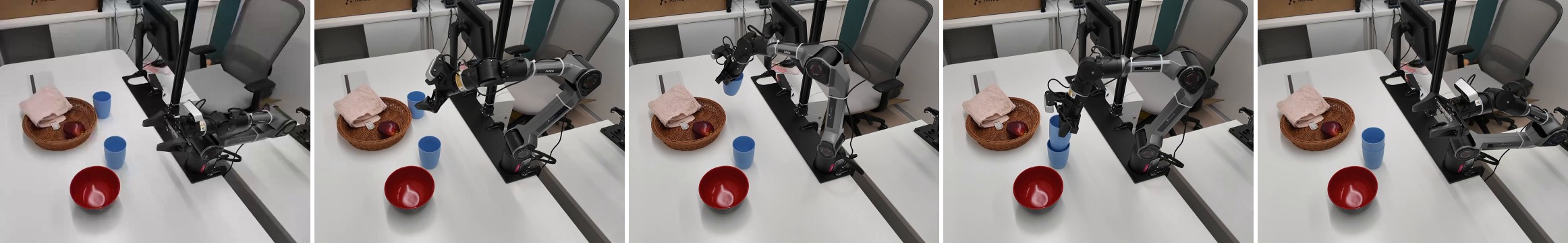} \\[1pt]
\rotatebox{90}{$\pi_{0.5}$ \rwok} & \includegraphics[width=\linewidth]{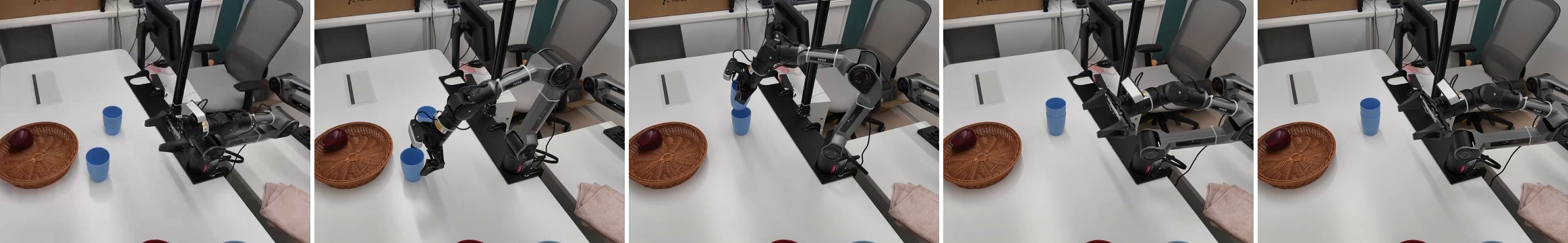} \\
\end{tabular}
\caption{\textbf{Real-world rollouts on the table-cleanup tasks.} Each task has one MIRAI rollout and one $\pi_{0.5}$ rollout. The five frames of each row are evenly spaced in time from the start to the end of the rollout. \rwok\ marks a successful rollout and \rwfail\ marks a failed rollout. The quoted text is the language instruction.}
\label{fig:rw_rollouts_cleanup}
\end{figure*}

\begin{figure*}[p]
\centering
\footnotesize
\setlength{\tabcolsep}{0pt}
\begin{tabular}{@{}>{\centering\arraybackslash}m{0.022\textwidth}@{}m{0.978\textwidth}@{}}
\multicolumn{2}{@{}l@{}}{\textbf{Pour.} \textit{``pour the cereal into the bowl, then place the bowl on the plate''}} \\[1pt]
\rotatebox{90}{MIRAI \rwok} & \includegraphics[width=\linewidth]{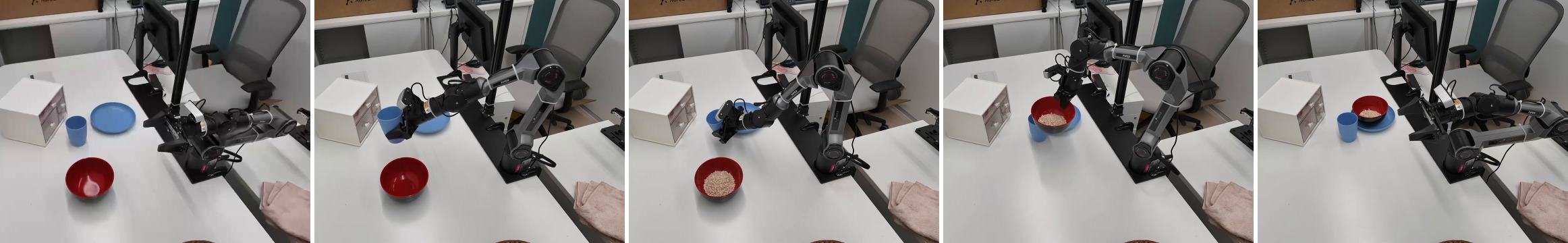} \\[1pt]
\rotatebox{90}{$\pi_{0.5}$ \rwfail} & \includegraphics[width=\linewidth]{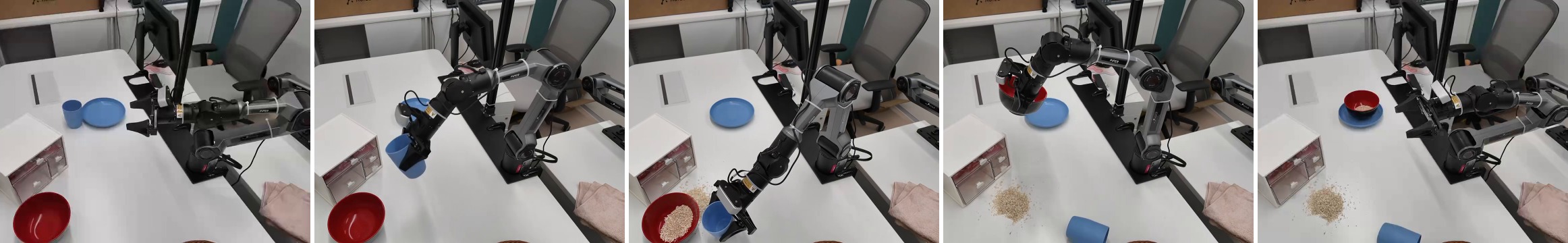} \\[6pt]
\multicolumn{2}{@{}l@{}}{\textbf{Drawer.} \textit{``open the drawer, take out the chocolate, and place it on the plate''}} \\[1pt]
\rotatebox{90}{MIRAI \rwok} & \includegraphics[width=\linewidth]{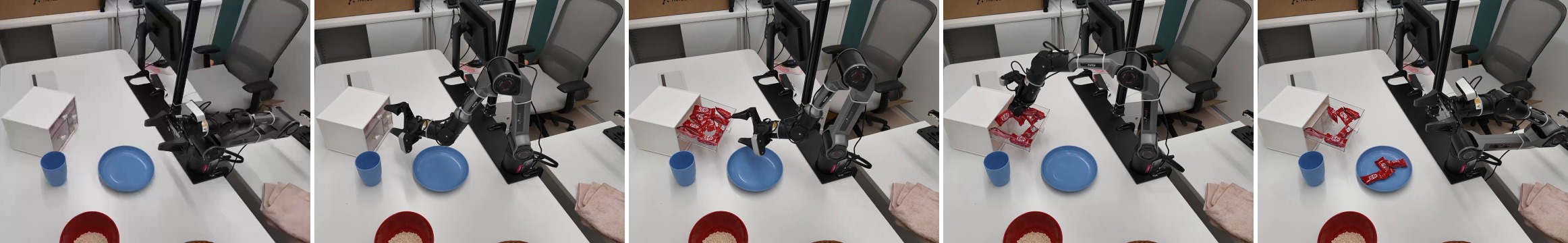} \\[1pt]
\rotatebox{90}{$\pi_{0.5}$ \rwfail} & \includegraphics[width=\linewidth]{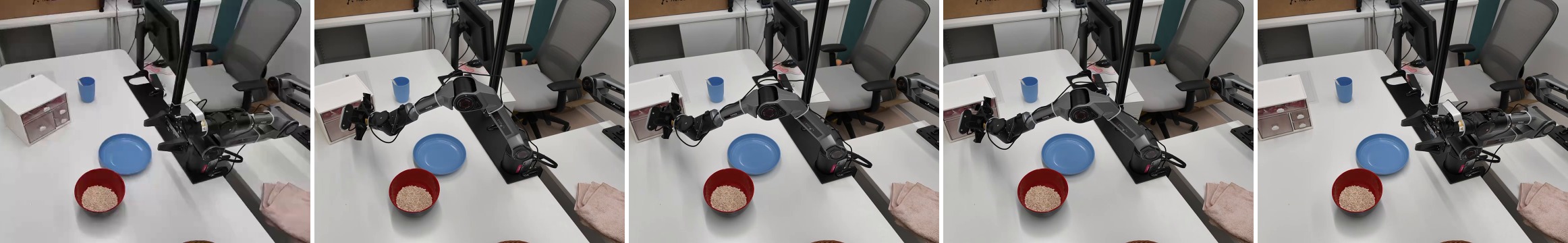} \\[6pt]
\multicolumn{2}{@{}l@{}}{\textbf{Spoon.} \textit{``pick up the spoon in the cup, put it into the bowl, then move the bowl to the center of the table''}} \\[1pt]
\rotatebox{90}{MIRAI \rwok} & \includegraphics[width=\linewidth]{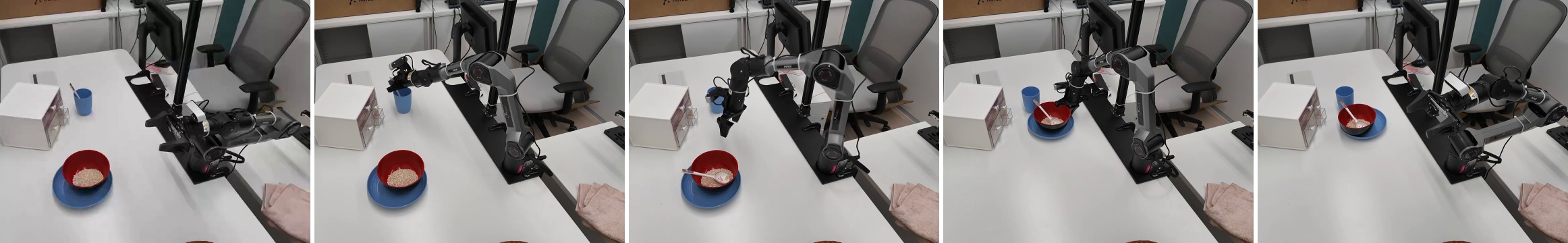} \\[1pt]
\rotatebox{90}{$\pi_{0.5}$ \rwfail} & \includegraphics[width=\linewidth]{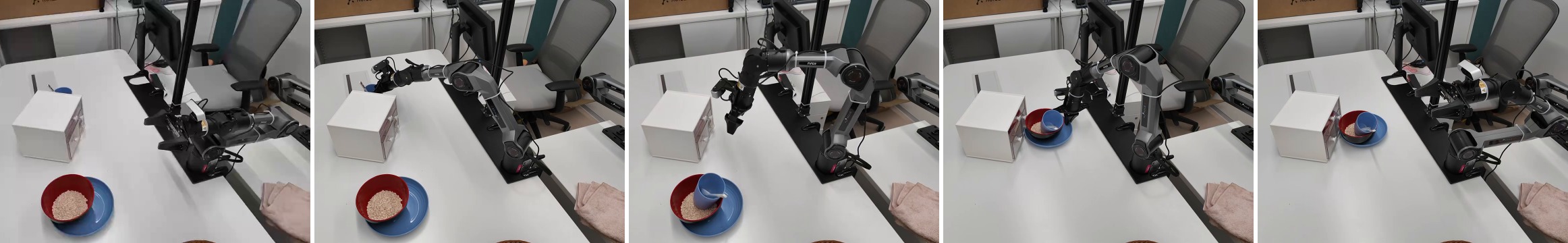} \\
\end{tabular}
\caption{\textbf{Real-world rollouts on the breakfast-preparation tasks.} The layout and notation follow Fig.~\ref{fig:rw_rollouts_cleanup}.}
\label{fig:rw_rollouts_breakfast}
\end{figure*}

\clearpage




\section{Quality of Imagined Futures}
\label{app:video_quality}

We measure how closely the imagined futures match the recorded futures on CALVIN.
We draw 100 windows from the scene-D validation episodes, one window per episode.
These episodes are not used in training.
Each window has 17 frames.
We report PSNR, SSIM, and LPIPS (AlexNet) over the 16 future frames.
Table~\ref{tab:video_quality} reports the results.

MIRAI generates futures that more closely match the recorded sequences than those produced by zero-shot Wan2.2 across all three metrics, with higher PSNR in all 100 windows. These results show that our two-stage training improves the fidelity of the imagined futures used by downstream modules.

\begin{table}[H]
\centering
\footnotesize
\caption{\textbf{Quality of imagined futures on CALVIN ABC$\rightarrow$D.}}
\label{tab:video_quality}
\begin{tabular*}{\columnwidth}{@{\extracolsep{\fill}}lccc@{}}
\toprule
Model & PSNR$\uparrow$ & SSIM$\uparrow$ & LPIPS$\downarrow$ \\
\midrule
Wan2.2-TI2V-5B (zero-shot) & 9.99 & 0.424 & 0.592 \\
MIRAI & \textbf{20.35} & \textbf{0.798} & \textbf{0.144} \\
\bottomrule
\end{tabular*}
\end{table}

\end{document}